\documentclass[letterpaper, 10 pt, conference]{ieeeconf}  %

\IEEEoverridecommandlockouts                              %

\usepackage{amsmath} %

\usepackage{amsmath}
\usepackage{amsfonts}
\usepackage{graphicx}
\usepackage{booktabs}
\usepackage{xcolor}
\usepackage{multirow}

\newif\ifanon
\ifdefined\ANON \anontrue \else \anonfalse \fi

\title{\LARGE \bf
Inspect-IL: Memory-Augmented Imitation Learning for Autonomous Infrastructure Inspection
}

\ifanon
\author{Anonymous Author(s)%
\thanks{*Claude supported manuscript editing and code review. The authors reviewed and revised all AI-assisted content, validated all results, and retain full responsibility.}%
}
\else
\author{Sunwoong Choi$^{1}$, Chen Tang$^{2}$ and Sriram Narasimhan$^{1,2}$%
\thanks{$^{1}$Department of Mechanical and Aerospace Engineering,
        UCLA, USA
        }%
\thanks{$^{2}$Department of Civil and Environmental Engineering,
        UCLA, USA%
        }%
\thanks{
        {\tt\small \{swchoi0501, ctangac, snarasim\}@ucla.edu}
        }%
\thanks{*Partial support for this work was provided by UCLA through its start-up grant to Narasimhan. Claude supported manuscript editing and code review. The authors reviewed and revised all AI-assisted content, validated all results, and retain full responsibility.}%
}
\fi

\begin{document}

\maketitle
\thispagestyle{empty}
\pagestyle{empty}

\begin{abstract}

Civil infrastructure requires frequent visual inspection to identify surface defects such as cracks and spalling. Autonomous platforms typically plan for geometric coverage and treat every surface as equally worth scanning, whereas a human inspector concentrates on the load-bearing members where damage is consequential. We present \textit{Inspect-IL}, a multimodal imitation learning policy that acquires this targeting behavior from expert teleoperated demonstrations. Alongside the current observation, the policy carries two persistent representations of the inspection state, a spatial memory built from the SLAM point cloud and a progress memory of which surfaces have been scanned and where unexplored space remains, and it predicts the defect it should be inspecting together with each chunk of actions. Evaluated in simulation on two layouts, Inspect-IL achieves a $25\%$ and $12\%$ increase in defect recall over the strongest baseline in each layout, and reproduces how the expert spends an episode, though it documents fewer defects.

\end{abstract}

\section{INTRODUCTION}

Civil infrastructure such as bridges, tunnels, dams, and buildings requires routine visual inspection to detect cracks, spalling, and corrosion before they compromise structural integrity. In the United States alone, over 600,000 bridges require periodic inspection, with deficiency rates that grow as infrastructure ages~\cite{asce2025report}, and the work is performed by human experts who physically access structures in hazardous locations, making it costly and limited by the availability of trained personnel. Autonomous platforms promise relief~\cite{halder2023review}, but most plan for geometric coverage: they scan systematically and treat every surface as equally worth looking at. A human inspector does not, concentrating on load-bearing members such as columns, where damage is consequential, and passing quickly over nominal surfaces. The gap is one of targeting rather than speed: an autonomous system can cover a structure completely and still miss the defects a trained inspector would have sought out.
 
Imitation learning offers a natural paradigm for bridging this gap, as it enables a robot to acquire the implicit decision-making heuristics of expert inspectors directly from teleoperated demonstrations, without requiring explicit rule engineering or reward function design~\cite{argall2009survey}. Recent advances in imitation learning have demonstrated that transformer-based architectures can effectively map high-dimensional visual and proprioceptive observations to continuous action sequences~\cite{zhao2023act, chi2023diffusion_policy}, yet the paradigm remains comparatively underexplored for infrastructure inspection. The design question this domain raises is not whether a policy should carry persistent state, which inspection shares with long-horizon manipulation and navigation and which memory-augmented policies already address~\cite{torne2025ptp, bpp2026}, but which state it should carry. Inspection turns on a particular record: which surfaces have been scanned, which defects have already been documented, and which regions remain unexplored. A policy without that record cannot distinguish between a defect it has never seen and one it photographed two minutes ago. We accordingly design the policy's persistent representations as task-specific realizations of this inspection state.

\begin{figure}[t]
\centering
\includegraphics[width=1.0\linewidth]{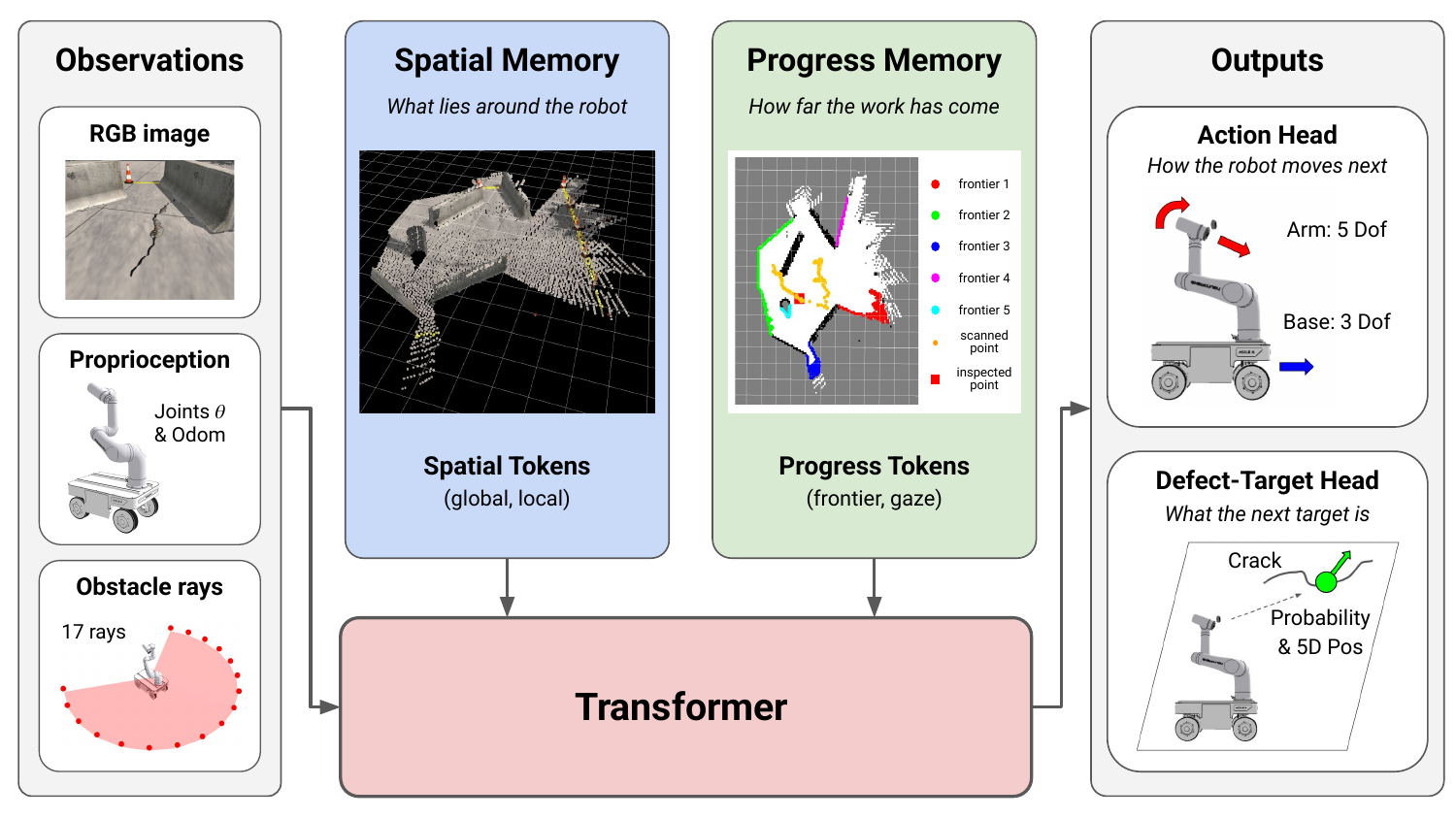}
\caption{Overview of Inspect-IL. The policy reads the current observation alongside a spatial and a progress memory, and emits an action chunk with the defect it should inspect next.}
\label{fig:overview}
\end{figure}

In this paper, we propose \textbf{Inspect-IL}, a multimodal imitation learning framework that encodes expert inspection strategies into an autonomous policy (Fig.~\ref{fig:overview}). Built on the Action Chunking with Transformers (ACT) architecture~\cite{zhao2023act}, our model conditions on the robot's current status, comprising RGB images, proprioception, and obstacle ranges around the base, and emits continuous 8-DOF actions (3 mobile base + 5 arm) in chunks. The question we study is which memory mechanisms serve inspection. Our answer is two memory modules and a prediction head, covering the scene the robot has mapped, the progress it has made, and the defect it should attend to next: (1) \textbf{Spatial memory} via a PointNeXt encoder~\cite{qian2022pointnext} that processes the real-time SLAM point cloud~\cite{labbe2019rtabmap} into global and local geometric features through a Perceiver-style cross-attention reducer~\cite{jaegle2021perceiver}, providing long-term 3D scene understanding that persists across the entire episode. (2) \textbf{Progress memory}, a set of tokens summarizing what the robot has already scanned and where unexplored space still lies: the surfaces it has swept and the defects it has documented, alongside the largest remaining frontier regions of the occupancy map. These tokens give the policy explicit awareness of inspection state to prevent redundant coverage. And (3) \textbf{Defect-target head} that names the defect the robot should be attending to, even when it is not currently in view, and feeds that prediction back into the policy through the decoder's shared queries.
 
Our contributions are as follows:
\begin{enumerate}
    \item We introduce \textbf{Inspect-IL}, an imitation learning framework for autonomous infrastructure inspection, a domain in which imitation learning remains relatively underexplored. It learns expert scanning strategies for a mobile manipulator in large-scale environments directly from teleoperated demonstrations, through \textbf{persistent representations of the inspection state}.
    \item We provide \textbf{experimental validation} in simulation across two environment layouts, 50 paired worlds each, showing that Inspect-IL recovers 0.86 of ground-truth cracks against 0.69 for coverage-based exploration and 0.42--0.68 for imitation-learning baselines.
\end{enumerate}

\section{Related Work}
\label{sec:relatedwork}

\textbf{Robotic infrastructure inspection.}
Inspection platforms range from UAVs for bridge and power line surveys~\cite{aerial_core} to quadrupeds for construction site monitoring~\cite{halder2023quadruped}, but most are teleoperated or serve as sensor carriers whose data is analyzed offline by human experts~\cite{halder2023review}. Work toward autonomy has largely adopted \textit{geometric coverage planning}, whether by frontier-based exploration~\cite{yamauchi1997frontier}, next-best-view selection~\cite{connolly1985nbv}, or coverage path planning~\cite{galceran2013coverage}, all of which treat every surface as equally worth looking at. A separate line of work applies machine learning to \textit{post-hoc defect detection} from collected imagery~\cite{macaulay2022ml}, which decouples the perception of defects from the decision of where to look. To our knowledge, no prior work learns this integrated inspection behavior end-to-end from expert demonstrations, which is the gap Inspect-IL addresses.

\textbf{3D scene understanding for robot learning.}
3D representations offer advantages over 2D images for robotic decision-making, as they encode spatial relationships, resolve multi-view occlusions, and enable precise localization. In \textit{manipulation}, policies exploit 3D through voxel grids~\cite{shridhar23a}, and, most relevant to our work, PolarNet~\cite{chen23b} and Act3D~\cite{gervet23a} operate directly on point clouds, validating point cloud backbones for policy learning. In \textit{navigation}, semantic goal methods build online spatial maps for exploration~\cite{georgakis2022}, VLN agents ground language instructions in spatial memory~\cite{navcot}, and DynaMem~\cite{dynamem2024} maintains a dynamic voxelized point cloud for open-vocabulary mobile manipulation. Both lines share a limitation: the 3D representation is a fixed snapshot of a confined workspace, or a modular lookup structure queried outside the control policy. We instead encode a live SLAM point cloud directly into the policy's transformer encoder, providing persistent spatial context.

\textbf{Memory-augmented imitation learning.}
Memory is an active direction in robot learning, since the imitation learning policies in widest use condition only on the current observation or a short fixed window~\cite{zhao2023act, chi2023diffusion_policy, fu2024mobilealoha}. Two broad strategies extend them.
\textit{Short-term memory}: recent history is supplied as state-action traces overlaid on the image~\cite{tracevla2024}, as a past-token prediction objective~\cite{torne2025ptp}, or as a perceptual-cognitive memory bank~\cite{memoryvla2026}. These resolve short-horizon ambiguities such as occlusion or contact detection, but maintain no persistent spatial awareness across large environments.
\textit{Long-horizon memory}: BPP~\cite{bpp2026} uses a VLM to select task-relevant keyframes from history, and MEM~\cite{mem2026} combines dense short-term video memory with compressed language summaries. These extend the temporal reach of memory but remain limited to household manipulation, where the environment is small and static. Both can summarize task progress, but neither grounds it in the scene: a keyframe or a language summary records that a subtask is done, not where. Inspection turns on metric state, namely which surfaces have been scanned, which defects have been documented, and which areas are unexplored.

\section{Inspect-IL}
\subsection{Problem Definition}

We seek to learn an inspection policy $\pi_\theta$ from expert teleoperated demonstrations. At each time step $t$, the robot receives an observation $o_t = (I_t, q_t, b_t)$, consisting of an RGB image $I_t \in \mathbb{R}^{H \times W \times 3}$ from the wrist-mounted camera, a proprioceptive state $q_t \in \mathbb{R}^{10}$, and an obstacle-ray vector $b_t \in \mathbb{R}^{17}$ giving the nearest obstacle along fixed directions around the mobile base. Each of the three describes only time $t$, so $o_t$ captures the robot's current status and carries no record of the episode so far (Sec.~\ref{sec:current}).

Each action $a_t \in \mathbb{R}^{8}$ specifies target joint velocities for the mobile base (3 Dof) and arm (5 Dof). Wrist pitch of the arm is excluded, being regulated automatically to keep the camera level with the ground plane. Given a dataset $\mathcal{D} = \{(o_t, a_{t:t+k}, u_t)\}$ of expert teleoperated demonstrations, in which every step carries an automatically generated inspection-target label $u_t$ recording the presence, position and viewing direction of the defect the expert was attending to, training minimizes a weighted $L_1$ loss over action chunks together with an auxiliary inspection-target loss (Sec.~\ref{sec:objective}).

\subsection{Policy Design}
\label{sec:architecture}

\begin{figure}[t]
\centering
\includegraphics[width=\linewidth]{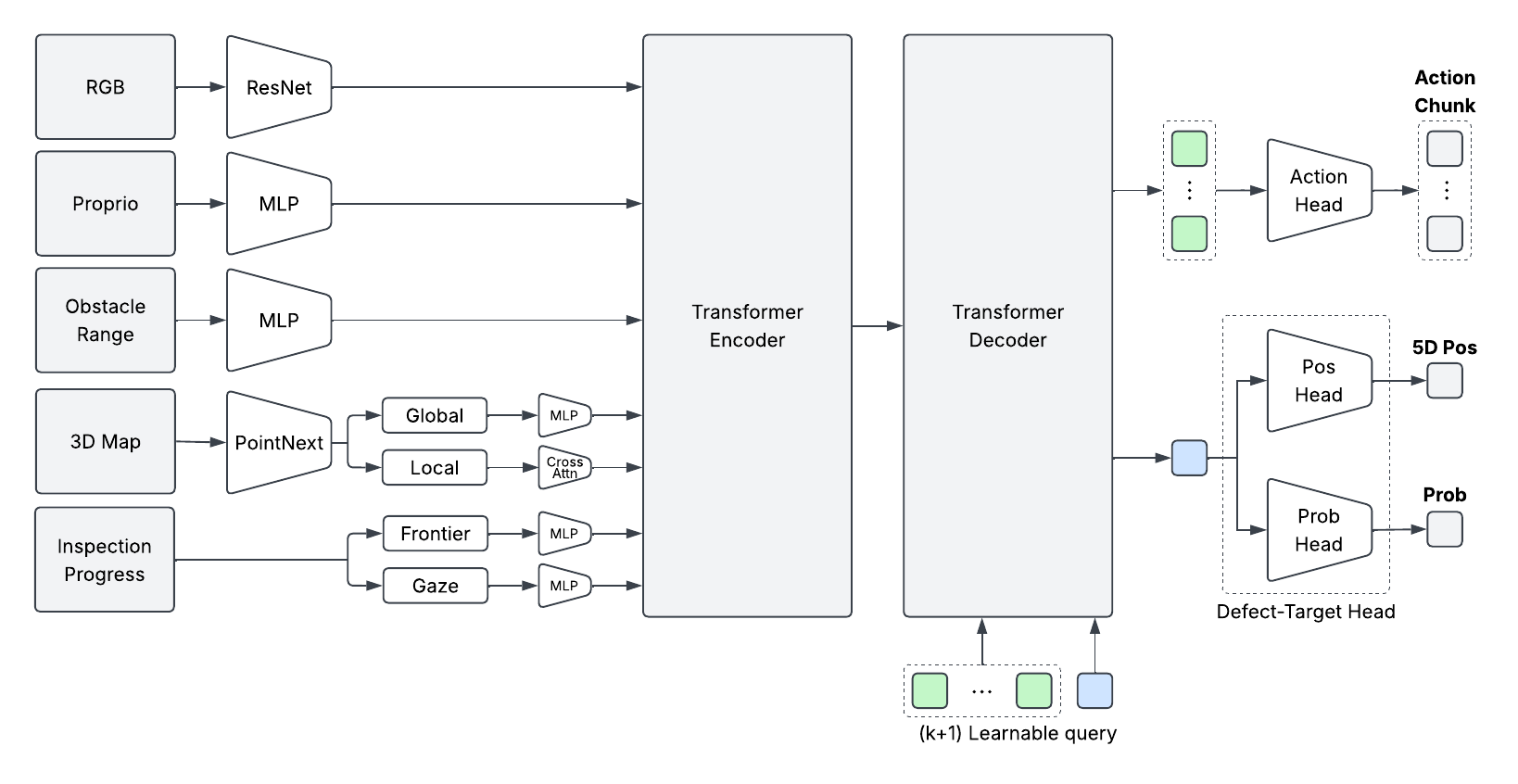}
\caption{Inspect-IL model architecture.}
\label{fig:architecture}
\end{figure}

Inspect-IL builds on the Action Chunking with Transformers (ACT) architecture~\cite{zhao2023act}. We add a defect-target head (Sec.~\ref{sec:defecthead}), which names what the robot should be inspecting, together with two modules that inject tokens into the transformer encoder and let the policy reason beyond the robot's current status (Sec.~\ref{sec:current}): spatial memory (Sec.~\ref{sec:spatial}) and progress memory (Sec.~\ref{sec:progress}). The full architecture is illustrated in Fig.~\ref{fig:architecture}.

Formally, these give the policy two persistent inputs alongside $o_t$: a spatial memory $\mathcal{M}^{\text{sp}}_t$ derived from the SLAM point cloud $\mathcal{P}_t \in \mathbb{R}^{N_t \times 6}$ (XYZ + RGB) accumulated by RTAB-Map~\cite{labbe2019rtabmap} up to time $t$, and a progress memory $\mathcal{M}^{\text{pr}}_t$ built from an inspection summary $S_t \in \mathbb{R}^{20 \times 13}$ and a frontier summary $F_t \in \mathbb{R}^{5 \times 6}$. Together with the inspection target $\hat{u}_t = (\hat{p}_t, \hat{c}_t)$, a presence probability paired with the target's position and viewing direction, the policy emits a chunk of $k$ future actions:
\begin{equation}
    (\hat{a}_{t:t+k},\ \hat{u}_t) = \pi_\theta(o_t, \mathcal{M}^{\text{sp}}_t, \mathcal{M}^{\text{pr}}_t).
\end{equation}

Every module emits tokens of a common width $d$, and a shared transformer encoder processes them as a single sequence. Its output serves as keys and values for a decoder whose layers first attend among the queries and then cross-attend to the encoder output. The decoder holds $k+1$ learned queries: $k$ action queries, which the action head reads to emit the entire chunk in one forward pass, and a single auxiliary query, which the defect-target head reads to predict what the robot should be inspecting (Sec.~\ref{sec:defecthead}). Because the decoder layers let the queries attend to one another before they read the encoder, the action queries can read the auxiliary query's state, so the representation that names the target also informs the motion the robot commits to.

\subsubsection{Current Status}
\label{sec:current}

The wrist image $I_t$ is passed through the vision encoder (ResNet-50) and its feature map is flattened into a sequence of spatial tokens (Appendix). The proprioceptive state $q_t$ comprises the mobile base pose $(x, y, \cos\psi, \sin\psi)$ and the $6$ arm joint positions, and is passed through a linear layer, entering as one token.

The obstacle rays answer a need specific to this task: the robot must work close to the structures it documents, so it needs a proximity signal that keeps it clear of them while staying close enough to inspect. Compact range vectors of this kind have long served as policy inputs for mapless navigation~\cite{tai2017mapless}; what differs here is where the signal goes. We give it to the policy rather than to a separate safety layer, so that the same forward pass that chooses where to look next also sees how much room the base has. $b_t$ reports the nearest obstacle along $17$ fixed directions spaced $15^{\circ}$ apart from $-120^{\circ}$ to $+120^{\circ}$ in the robot frame, saturating at a maximum range when a ray is clear. We scale it by that maximum range and pass it through a two-layer MLP, entering as one token.

\subsubsection{Defect-Target Head}
\label{sec:defecthead}

An action chunk commits the robot to $k$ steps of motion from a single observation, but an inspection target is usually farther away than one chunk. A crack noticed across the room takes many chunks to reach, and the expert rarely drives straight to it, scanning other surfaces on the way, so the motion alone does not reveal which defect is being pursued. We therefore ask the policy to name the target it ought to be inspecting alongside the action chunk, even when that target is not currently in view.

The last of the decoder's $k+1$ queries is reserved for this. Two heads read it: a linear layer giving the presence $\hat{p}_t$ through a sigmoid, and a two-layer MLP emitting a $5$-D target $\hat{c}_t$. $\hat{c}_t$ holds the target's position, $(x, y)$ in the base frame and height $z$ in the map frame, and $(\cos\Delta, \sin\Delta)$, the viewing direction, in the camera frame whose $+x$ axis is the current gaze. The frames are mixed on purpose: the position steers the base, for which the base frame is the natural reference, while the viewing direction steers the camera, for which the base's forward axis is irrelevant. At deployment the controller executes only the action chunk and never reads $\hat{u}_t$: the head is an auxiliary training signal, and its value lies in the representation it forces the action queries to share.

\subsubsection{Spatial Memory}
\label{sec:spatial}

The wrist image shows only what the camera faces right now, while inspection unfolds over a scene larger than any one view. Spatial memory is derived from the real-time SLAM point cloud $\mathcal{P}_t$ generated by RTAB-Map~\cite{labbe2019rtabmap}. The map grows as the robot explores, so at each policy call we draw a fixed $N$ points from it uniformly at random, duplicating points while the map is still smaller than $N$. This keeps the encoder's cost constant while the sample still spans the map's current extent. The sample is then normalized in position and color (Appendix). The prepared cloud is passed to a PointNeXt-B encoder~\cite{qian2022pointnext} pretrained on the S3DIS dataset~\cite{armeni2016s3dis}. We keep this encoder frozen and train only the modules that read from it. PointNeXt produces both a global feature vector $g_t \in \mathbb{R}^{d_g}$ via max pooling over the final encoder output, and a set of regional point features $\{h_i\}_{i=1}^{M} \in \mathbb{R}^{d_r}$ with corresponding 3D coordinates $\{p_i\}_{i=1}^{M} \in \mathbb{R}^{3}$ read from an intermediate stage of the encoder, where $M = N/64$ is fixed by the downsampling that precedes it.

To inject these 3D features into the transformer without overwhelming the token budget, we employ a Perceiver-style cross-attention reducer~\cite{jaegle2021perceiver}: a fixed set of $R$ learnable queries cross-attend to the regional features and their coordinates, producing $R$ compressed spatial tokens, which are appended to the transformer encoder input alongside the projected global feature (Appendix). The global feature carries the overall geometry of the inspected environment, while the cross-attended regional features carry local structures such as obstacles, corners, or the faces of a column. Because the SLAM map grows as the robot explores, both are recomputed at every policy call.

\subsubsection{Progress Memory}
\label{sec:progress}

Spatial memory encodes \textit{what the robot has seen}, geometrically. Inspection also depends on how far the work has advanced: which defects have already been documented, and which space remains unexplored. We supply both explicitly as progress memory, assembled from two summaries that are cheap to compute and that the policy would otherwise have to infer from raw geometry.

The inspection summary $S_t \in \mathbb{R}^{20 \times 13}$ encodes \textit{what the robot has already covered}, its own record of where it has looked and what it has documented. Its rows hold the current gaze point, $15$ clusters of previously scanned surface seeded by farthest point sampling~\cite{qi2017pointnetpp} and ordered oldest-first by mean recency, and $4$ slots for inspected defects, with both blocks zero-padded when fewer exist. Each row records where the surface is, how much of it was seen and from which directions, how recently, and which of the three kinds it is (Appendix).

The frontier summary $F_t \in \mathbb{R}^{5 \times 6}$ encodes \textit{where the robot has not yet been}, the work that remains. It holds the five largest frontier regions~\cite{yamauchi1997frontier} of the occupancy map, largest first and zero-padded, each described by its centroid, its size in cells as a proxy for information gain, its distance from the robot, and a base-frame unit direction. Frontier cells outside the designated inspection zone, whose boundary the robot detects from the caution lines on the floor, are discarded before the regions are formed, so the summary only ever points at unexplored space inside the work area. Each row of $S_t$ and $F_t$ is passed through a shared two-layer MLP, giving $25$ tokens in total, one per row (Appendix).

\subsection{Inspection-Target Labels}
\label{sec:labels}

Presence does not mean that a defect is in view, but that one is worth attending to: discovered, not yet documented, and still recent enough to act on. We derive it automatically from each demonstration, with no manual annotation. A target becomes active when its surface first enters the SLAM map and stops being active once the expert photographs it, and every step in that window scores how well the camera actually read it. Let $y_t$ be the point the camera is looking at, $\rho_t$ its range from the camera and $\gamma_t$ the current viewing direction, and let $x_n$ and $v_n$ be target $n$'s position and ideal viewing direction. The score is a product of three factors:
\begin{equation}
\begin{aligned}
    \kappa_{t,n} &= \underbrace{\exp\!\left(-\left(\frac{\lVert y_t - x_n \rVert}{\rho_t \tan(\Phi/2)}\right)^{2}\right)}_{\text{framing}} \\
    & \cdot \underbrace{\text{clip}\!\left(\frac{R_{\text{far}} - \rho_t}{R_{\text{far}} - R_{\text{near}}},\, 0,\, 1\right)}_{\text{proximity}} \cdot \underbrace{\left[\max\!\left(\gamma_t^{\top} v_n,\, 0\right)\right]^{\alpha}}_{\text{incidence}},
\end{aligned}
\end{equation}
where $\Phi$ is the camera's horizontal field of view, so $\rho_t \tan(\Phi/2)$ is the half-width of the frame at that range and the framing term asks how far the gaze missed the target relative to it; $R_{\text{near}}$ and $R_{\text{far}}$ bound the range over which a look is informative; and $\alpha$ sharpens the incidence cone. Positions and directions are taken in the horizontal plane. The incidence term applies only to a defect on a vertical face such as a column, where a crack is legible only when approached along its surface normal, and is fixed to $1$ otherwise. We classify each target as vertical or floor from the local surface normal of the mapped points around it, without annotation. A look through a mapped wall scores zero, by a ray cast across the occupancy grid (Appendix).

Presence is then a causal leaky maximum of $\kappa_{t,n}$, the best look so far, decayed. At each step it takes the larger of the current score and the previous value shrunk by a fixed half-life, and never below the level a discovered target is held at:
\begin{equation}
    p_{t,n} = \max\!\left(\kappa_{t,n},\, \beta\, p_{t-1,n},\, \tau\,\mathbf{1}\!\left[\exists\, t' \le t : \kappa_{t',n} \ge \tau\right]\right),
\end{equation}
where $\beta = 2^{-1/T_{1/2}}$ is the per-step decay factor for a half-life of $T_{1/2}$ steps, and $\tau$ is a single constant serving two roles at once: the indicator marks a target as discovered as soon as one look scores at least $\tau$, and from then on $\tau$ is the floor presence cannot fall below. Between refreshes presence fades, but only to that floor, so a discovered defect stays pending while the robot drives, turns, or looks elsewhere, whereas a target no look ever earned decays to exactly zero. When several are pending, presence reports the strongest, $p_t = \max_n p_{t,n}$, and the position and direction describe that one, which lets the label follow an expert who does not inspect defects in the order they were found.

\subsection{Training Objective}
\label{sec:objective}

We train Inspect-IL on ACT's $L_1$ loss over action chunks~\cite{zhao2023act}, and add the two terms that supervise the defect-target head (Sec.~\ref{sec:defecthead}):
\begin{equation}
\begin{split}
    \mathcal{L} &= \mathbb{E}_{(o_t, a_{t:t+k}, u_t) \sim \mathcal{D}} \left[ \frac{1}{k d_a} \sum_{j=0}^{k-1} w_{t+j} \| \hat{a}_{t+j} - a_{t+j} \|_1 \right] \\
    &\quad + \lambda_p \, \text{BCE}(\hat{p}_t, p_t) + \lambda_r \, \frac{\sum_t p_t \, \text{SmoothL1}(\hat{c}_t, c_t)}{\sum_t p_t + \epsilon},
\end{split}
\end{equation}
where $d_a$ is the action dimension, $w_{t+j}$ weights each step of the action chunk, and $\lambda_p$ and $\lambda_r$ weight the presence and target terms. The target term is normalized by the total presence in the minibatch so its scale does not depend on how many targets are pending. $L_1$ is measured in the normalized action space the policy predicts in.

\begin{table}[t]
\centering
\small
\caption{Per-category weights of the action loss.}
\label{tab:weights}
\begin{tabular}{llc}
\toprule
Category & Condition & $w$ \\
\midrule
\multirow{3}{*}{\shortstack[l]{Photograph\\phase}} & approach ($60$ to $30$ steps before)     & 3.0 \\
                                  & zoom ($30$ steps before the photograph) & 5.0 \\
                                  & retreat ($30$ steps after)               & 2.0 \\
\midrule
\multirow{3}{*}{\shortstack[l]{Obstacle\\proximity}} & critical ($< 0.6$~m in any direction) & 10.0 \\
                                    & obstacle on both sides                & 5.0 \\
                                    & obstacle on one side                  & 1.5 \\
\midrule
\multirow{2}{*}{\shortstack[l]{Robot\\control}} & base control - boost           & 1.5 \\
                               & arm control - linear or rotate & 1.5 \\
\midrule
Otherwise & no other category applies & 1.0 \\
\bottomrule
\end{tabular}
\end{table}

Not all actions matter equally. The moments that decide inspection quality (approaching a defect, zooming in to document it, retreating afterwards) occupy a small fraction of a trajectory, and an unweighted L1 lets them be averaged away by the transit that surrounds them. We therefore scale each time step of the action loss by $w_{t+j}$, read from categories the demonstration already records: the phase around each photograph, the proximity of obstacles, and the control mode of the base and arm (Table~\ref{tab:weights}). Where categories overlap we take the maximum rather than the sum or the product, so a zoom performed beside a column is weighted by whichever concern dominates instead of compounding into an outlier.

Presence is trained by binary cross-entropy, evaluated on the head's pre-sigmoid output for numerical stability, against a \textit{soft} label: $p_t$ lives in $[0,1]$ and decays as a target is forgotten, so the head is asked to reproduce the operator's fading confidence rather than a hard indicator of visibility. The target is trained by a SmoothL1 over all five dimensions, weighted by that same presence, so no threshold is needed: a step with no target contributes no error, while presence itself remains supervised through the preceding term. Position and direction are standardized per dimension before the loss, with statistics gathered over the steps where a target is present.

\section{Experiments}
\label{sec:result}

We design our experiments to answer the following questions: 
\textbf{Q1.} Can Inspect-IL learn expert inspection strategies that outperform traditional coverage-based exploration?
\textbf{Q2.} Does retaining inspection state improve performance over imitation learning policies conditioned on the current observation alone?
\textbf{Q3.} How closely does Inspect-IL reproduce the human expert's inspection strategy?
\textbf{Q4.} How does each component contribute to overall performance?

\subsection{Experimental Setup}

\begin{figure}[t]
    \centering
    \includegraphics[width=0.48\linewidth]{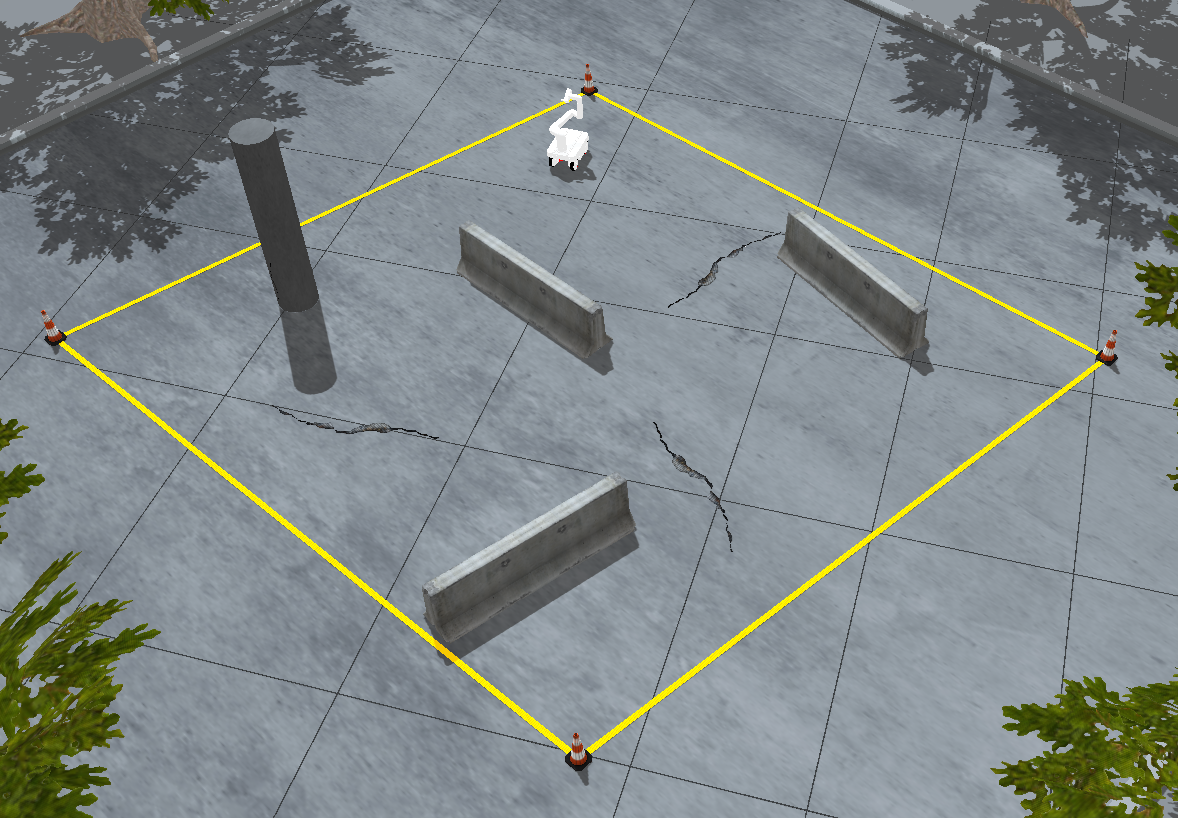}
    \includegraphics[width=0.48\linewidth]{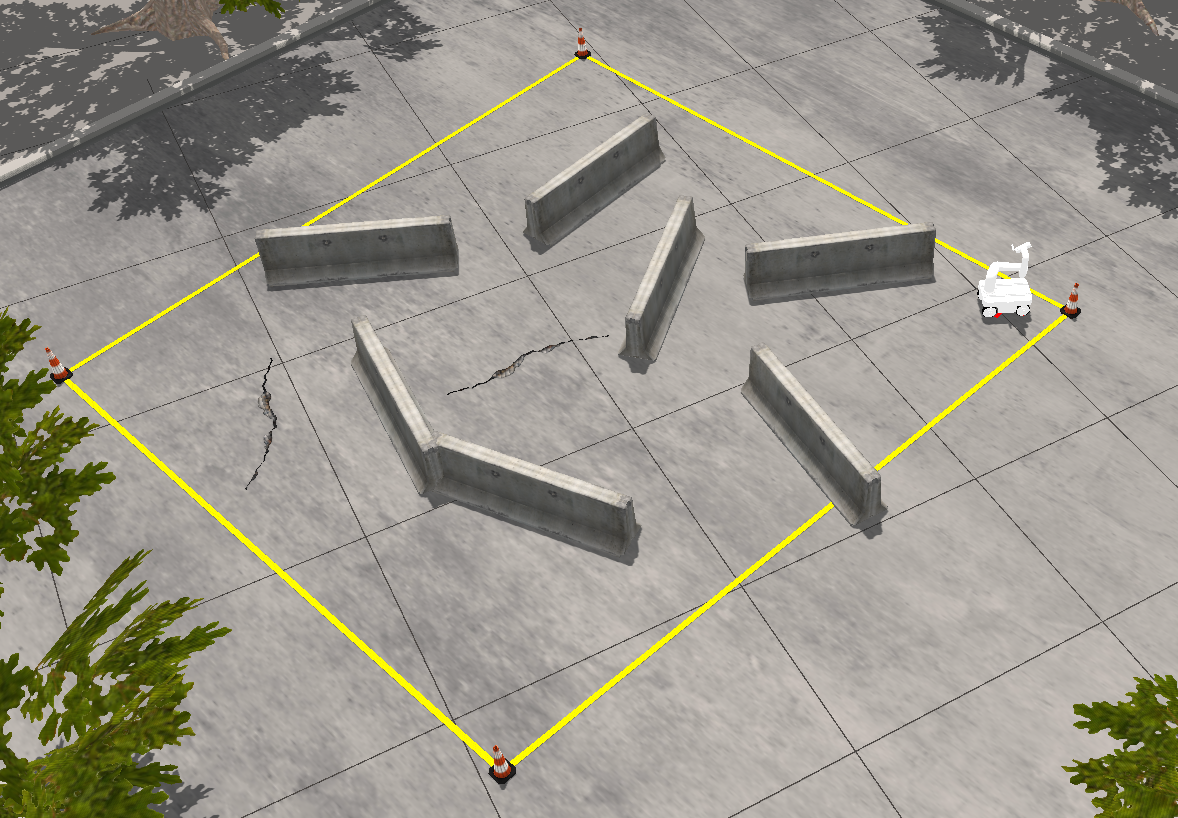}
    \caption{Evaluation layouts: (left) \textit{Inspection}, with three barriers and a column, (right) \textit{Traversal}, with seven barriers and no column.}
    \label{fig:task}
\end{figure}

\textbf{Task.} We evaluate on two environment layouts (Fig.~\ref{fig:task}) that share a single objective, to locate and photograph every crack within a designated inspection zone of approximately $10\times10$~m, but differ in scene structure. \textit{Inspection} places three jersey barriers and a column, with three floor cracks and one crack on a column face. \textit{Traversal} places seven barriers and no column, with two floor cracks, in a denser obstacle field that must be driven through. An episode ends after 1500 time steps, or early once the robot has returned to its start and stopped acting. Obstacles are non-physical: an overlap between the robot's collision box and an obstacle's collision box is recorded as a collision, but the episode continues.

\textbf{Metrics.} \textit{Inspection recall} is the fraction of ground-truth cracks documented, where a crack counts as documented if it falls within the camera frame at the photo's aim point and is unoccluded; we report it separately for floor and column cracks, alongside \textit{Precision} and mean \textit{Aim error}. \textit{Zone coverage} is the fraction of the inspection zone whose occupancy-grid cells become known, and the \textit{Column scan fraction} the share of all scanned surface points that fall on the column. \textit{Non-inspection dwell} counts the gaze samples the camera piled onto a single spot without producing a photograph, so a lower value means less attention spent on nothing. \textit{Duplication} is the number of re-inspections of an already-documented crack, and \textit{Collisions} the virtual collisions, measured as penetrations of obstacle bounding volumes. \textit{Yaw effort} is how much the base rotates over the course of the task, $\sum|\omega|$ over the episode. \textit{Home distance} is how far the base ends from its start. \textit{First defect} is the time to the first documented crack, averaged over the episodes in which one was found. We also report \textit{Path length} and \textit{Duration}.

\textbf{Data Collection.} We collect 400 expert demonstrations in the Gazebo simulator via joystick teleoperation under varied lighting conditions. RGB, proprioception and the map point cloud are logged at 15 Hz, the rate at which the robot is also controlled, from a simulated Intel RealSense D455. RTAB-Map builds the 3D map at 2 Hz with a grid size of 10 cm from RGB (640x360), depth (640x360) and IMU (200 Hz).

\textbf{Implementation Details.} Training is performed on a single NVIDIA RTX PRO 6000 (96 GB) with a ResNet-50 visual backbone fine-tuned at a learning rate of $2\times10^{-5}$, a frozen PointNeXt-B point-cloud encoder pretrained on S3DIS Area-5, and all remaining modules at $4\times10^{-5}$. We train for 15000 epochs with AdamW (weight decay $10^{-4}$), batch size 120, chunk size 20, hidden dimension 512, feed-forward dimension 3200, and $\lambda_p = \lambda_r = 0.5$. The transformer uses $4$ encoder and $7$ decoder layers with $8$ attention heads throughout. Inference runs on an NVIDIA RTX 3060 Laptop GPU (6 GB).

\textbf{Baselines.} We compare against both traditional planning methods and learning-based approaches: (1) \textit{Frontier-based exploration}~\cite{yamauchi1997frontier}, which drives toward frontier regions until the zone is covered, with YOLOv9~\cite{wang2024yolov9} for defect detection; (2) \textit{ACT (vanilla)}~\cite{zhao2023act}, conditioned only on the current observation, without the memory, defect-target and loss-weighting components of Inspect-IL; and (3) \textit{Diffusion Policy}~\cite{chi2023diffusion_policy}, a diffusion-based visuomotor policy. We additionally report \textit{human} teleoperation as an upper bound. All learned policies are trained on the same demonstration set.

\subsection{Simulation Evaluation}

\begin{table*}[t]
\centering
\footnotesize
\setlength{\tabcolsep}{2pt}
\caption{Comparison against planning and imitation-learning baselines on 50 paired evaluation worlds per layout.}
\label{tab:baselines}
\begin{tabular}{@{}lcccccccccc@{}}
\toprule
& \multicolumn{5}{c}{\textsc{Inspection}} & \multicolumn{5}{c}{\textsc{Traversal}} \\
\cmidrule(lr){2-6}\cmidrule(lr){7-11}
Metric & Inspect-IL & ACT & DP & Frontier & Human & Inspect-IL & ACT & DP & Frontier & Human \\
\midrule
Recall $\uparrow$          & \textbf{0.86}$\pm$0.18 & 0.42$\pm$0.25 & 0.68$\pm$0.23 & \underline{0.69}$\pm$0.21 & 1.00$\pm$0.00 & \textbf{0.83}$\pm$0.26 & 0.55$\pm$0.34 & \underline{0.74}$\pm$0.32 & 0.68$\pm$0.33 & 1.00$\pm$0.00 \\
\quad floor $\uparrow$     & \textbf{0.89}$\pm$0.20 & 0.43$\pm$0.31 & 0.75$\pm$0.27 & \underline{0.82}$\pm$0.21 & 1.00$\pm$0.00 & -- & -- & -- & -- & -- \\
\quad column $\uparrow$    & \textbf{0.80}$\pm$0.40 & 0.40$\pm$0.49 & \underline{0.46}$\pm$0.50 & 0.32$\pm$0.47 & 1.00$\pm$0.00 & -- & -- & -- & -- & -- \\
Precision $\uparrow$       & \textbf{1.00}$\pm$0.00 & 0.91$\pm$0.26 & \textbf{1.00}$\pm$0.00 & \underline{0.94}$\pm$0.11 & 1.00$\pm$0.00 & \textbf{0.98}$\pm$0.10 & \textbf{0.98}$\pm$0.15 & \textbf{0.98}$\pm$0.08 & 0.88$\pm$0.26 & 1.00$\pm$0.00 \\
Aim error (m) $\downarrow$ & \textbf{0.35}$\pm$0.17 & 0.47$\pm$0.24 & \underline{0.37}$\pm$0.17 & 0.64$\pm$0.21 & 0.30$\pm$0.15 & \textbf{0.34}$\pm$0.14 & 0.40$\pm$0.24 & \underline{0.36}$\pm$0.19 & 0.66$\pm$0.19 & 0.33$\pm$0.14 \\
Zone coverage $\uparrow$   & \underline{0.96}$\pm$0.06 & 0.89$\pm$0.12 & 0.94$\pm$0.06 & \textbf{0.97}$\pm$0.03 & 0.99$\pm$0.01 & \textbf{0.92}$\pm$0.08 & 0.85$\pm$0.12 & 0.88$\pm$0.10 & \underline{0.89}$\pm$0.07 & 0.99$\pm$0.01 \\
Column scan frac.          & 0.18$\pm$0.11 & 0.16$\pm$0.15 & 0.19$\pm$0.13 & 0.01$\pm$0.02 & 0.24$\pm$0.03 & -- & -- & -- & -- & -- \\
Non-insp. dwell $\downarrow$ & \textbf{19.8}$\pm$8.3 & 24.6$\pm$9.0 & 28.7$\pm$9.2 & \underline{20.8}$\pm$11.2 & 16.9$\pm$2.4 & \textbf{19.9}$\pm$7.5 & 44.9$\pm$12.5 & 40.3$\pm$8.6 & \underline{38.6}$\pm$9.2 & 15.0$\pm$1.9 \\
Duplication $\downarrow$   & \textbf{0.00}$\pm$0.00 & 1.96$\pm$3.71 & \underline{0.56}$\pm$0.91 & \textbf{0.00}$\pm$0.00 & 0.00$\pm$0.00 & \textbf{0.00}$\pm$0.00 & \underline{0.19}$\pm$0.39 & 0.46$\pm$0.65 & \textbf{0.00}$\pm$0.00 & 0.00$\pm$0.00 \\
Path length (m) $\downarrow$ & \underline{31.13}$\pm$6.23 & 31.66$\pm$9.08 & 32.11$\pm$6.15 & \textbf{30.24}$\pm$2.48 & 29.74$\pm$4.17 & \underline{30.71}$\pm$6.02 & 34.11$\pm$11.56 & \textbf{30.19}$\pm$7.47 & 31.74$\pm$2.79 & 31.51$\pm$4.77 \\
Duration (s) $\downarrow$  & \textbf{83.2}$\pm$16.2 & 88.8$\pm$19.9 & \underline{87.4}$\pm$16.6 & 98.9$\pm$5.5 & 73.6$\pm$8.5 & \underline{87.7}$\pm$15.7 & 89.8$\pm$19.3 & \textbf{85.5}$\pm$19.2 & 99.2$\pm$6.4 & 73.7$\pm$8.1 \\
Collisions $\downarrow$    & \underline{0.12}$\pm$0.32 & 0.68$\pm$0.90 & 0.20$\pm$0.53 & \textbf{0.00}$\pm$0.00 & 0.00$\pm$0.00 & \underline{1.10}$\pm$1.10 & 1.14$\pm$1.20 & 1.84$\pm$1.32 & \textbf{0.06}$\pm$0.24 & 0.18$\pm$0.52 \\
\bottomrule
\end{tabular}

\vspace{1mm}
\begin{minipage}{\textwidth}
\scriptsize
\raggedleft
Best in \textbf{bold}, second best \underline{underlined}; human
teleoperation is an upper bound and is never marked. Column scan fraction has
no preferred direction and is unmarked.
\end{minipage}
\end{table*}

\begin{table*}[t]
\centering
\footnotesize
\setlength{\tabcolsep}{2pt}
\caption{Module ablations on the Inspect-IL architecture, on the same 50 paired worlds per layout.}
\label{tab:ablations}
\begin{tabular}{@{}lcccccccccc@{}}
\toprule
& \multicolumn{5}{c}{\textsc{Inspection}} & \multicolumn{5}{c}{\textsc{Traversal}} \\
\cmidrule(lr){2-6}\cmidrule(lr){7-11}
Metric & Inspect-IL & $-$defect head & $-$spatial & $-$progress & $-$obstacle & Inspect-IL & $-$defect head & $-$spatial & $-$progress & $-$obstacle \\
\midrule
Recall $\uparrow$          & 0.86$\pm$0.18 & \underline{0.79}$\pm$0.19 & 0.83$\pm$0.18 & \textcolor{red}{\textbf{0.52}}$\pm$0.23 & \underline{0.79}$\pm$0.21 & 0.83$\pm$0.26 & \underline{0.82}$\pm$0.26 & 0.86$\pm$0.22 & \textcolor{red}{\textbf{0.68}}$\pm$0.33 & 0.83$\pm$0.24 \\
\quad floor $\uparrow$     & 0.89$\pm$0.20 & 0.83$\pm$0.20 & 0.85$\pm$0.21 & \textcolor{red}{\textbf{0.55}}$\pm$0.26 & \underline{0.81}$\pm$0.22 & -- & -- & -- & -- & -- \\
\quad column $\uparrow$    & 0.80$\pm$0.40 & \underline{0.66}$\pm$0.47 & 0.76$\pm$0.43 & \textcolor{red}{\textbf{0.44}}$\pm$0.50 & 0.72$\pm$0.45 & -- & -- & -- & -- & -- \\
Precision $\uparrow$       & 1.00$\pm$0.00 & 1.00$\pm$0.00 & 1.00$\pm$0.00 & 1.00$\pm$0.00 & \textcolor{red}{\textbf{0.99}}$\pm$0.05 & \underline{0.98}$\pm$0.10 & \underline{0.98}$\pm$0.10 & \textcolor{red}{\textbf{0.97}}$\pm$0.12 & 0.99$\pm$0.07 & \textcolor{red}{\textbf{0.97}}$\pm$0.11 \\
Aim error (m) $\downarrow$ & \underline{0.35}$\pm$0.17 & \textcolor{red}{\textbf{0.40}}$\pm$0.15 & 0.34$\pm$0.15 & 0.28$\pm$0.14 & \underline{0.35}$\pm$0.17 & 0.34$\pm$0.14 & \textcolor{red}{\textbf{0.46}}$\pm$0.22 & \underline{0.38}$\pm$0.19 & 0.32$\pm$0.18 & 0.34$\pm$0.18 \\
Zone coverage $\uparrow$   & \underline{0.96}$\pm$0.06 & \underline{0.96}$\pm$0.05 & \underline{0.96}$\pm$0.04 & \textcolor{red}{\textbf{0.92}}$\pm$0.09 & 0.97$\pm$0.04 & 0.92$\pm$0.08 & \underline{0.91}$\pm$0.09 & 0.93$\pm$0.07 & \textcolor{red}{\textbf{0.89}}$\pm$0.08 & 0.94$\pm$0.05 \\
Column scan frac.          & 0.18$\pm$0.11 & 0.15$\pm$0.09 & 0.18$\pm$0.12 & 0.22$\pm$0.20 & 0.17$\pm$0.10 & -- & -- & -- & -- & -- \\
Non-insp. dwell $\downarrow$ & 19.8$\pm$8.3 & \underline{20.2}$\pm$7.7 & \underline{20.2}$\pm$9.6 & \textcolor{red}{\textbf{20.5}}$\pm$8.0 & \textcolor{red}{\textbf{20.5}}$\pm$7.8 & 19.9$\pm$7.5 & \textcolor{red}{\textbf{22.7}}$\pm$11.5 & 20.3$\pm$8.9 & \underline{21.1}$\pm$7.9 & \underline{21.1}$\pm$8.0 \\
Duplication $\downarrow$   & 0.00$\pm$0.00 & 0.00$\pm$0.00 & 0.00$\pm$0.00 & \textcolor{red}{\textbf{2.45}}$\pm$4.68 & 0.00$\pm$0.00 & 0.00$\pm$0.00 & 0.00$\pm$0.00 & \underline{0.02}$\pm$0.14 & \textcolor{red}{\textbf{0.22}}$\pm$0.47 & 0.00$\pm$0.00 \\
Path length (m) $\downarrow$ & 31.13$\pm$6.23 & \underline{32.92}$\pm$6.47 & 32.53$\pm$6.41 & 31.82$\pm$7.02 & \textcolor{red}{\textbf{33.03}}$\pm$5.87 & 30.71$\pm$6.02 & 30.47$\pm$6.63 & \textcolor{red}{\textbf{31.46}}$\pm$7.01 & \underline{31.43}$\pm$6.56 & 31.26$\pm$5.30 \\
Duration (s) $\downarrow$  & 83.2$\pm$16.2 & 88.3$\pm$14.4 & \underline{88.4}$\pm$14.5 & \textcolor{red}{\textbf{89.0}}$\pm$15.7 & \underline{88.4}$\pm$13.8 & 87.7$\pm$15.7 & \textcolor{red}{\textbf{90.3}}$\pm$15.9 & 87.5$\pm$17.2 & 88.3$\pm$16.0 & \underline{89.4}$\pm$13.6 \\
Collisions $\downarrow$    & 0.12$\pm$0.32 & 0.18$\pm$0.48 & \underline{0.22}$\pm$0.58 & 0.12$\pm$0.38 & \textcolor{red}{\textbf{0.24}}$\pm$0.59 & 1.10$\pm$1.10 & \underline{1.14}$\pm$1.08 & 1.10$\pm$1.27 & 0.80$\pm$0.85 & \textcolor{red}{\textbf{1.32}}$\pm$1.03 \\
Yaw effort $\downarrow$    & 190$\pm$61 & 204$\pm$57 & \underline{207}$\pm$57 & 203$\pm$69 & \textcolor{red}{\textbf{212}}$\pm$50 & 229$\pm$70 & 217$\pm$66 & \textcolor{red}{\textbf{234}}$\pm$91 & 227$\pm$80 & \underline{233}$\pm$65 \\
Home dist.\ (m) $\downarrow$ & 1.91$\pm$2.57 & \underline{2.85}$\pm$2.84 & 2.77$\pm$2.73 & \textcolor{red}{\textbf{3.16}}$\pm$2.94 & 2.17$\pm$2.42 & 2.05$\pm$2.21 & \textcolor{red}{\textbf{3.26}}$\pm$3.08 & \underline{2.41}$\pm$2.51 & 2.31$\pm$2.57 & 2.31$\pm$2.08 \\
1st defect (s) $\downarrow$ & 9.5$\pm$5.5 & 10.7$\pm$8.2 & \underline{11.8}$\pm$8.3 & \textcolor{red}{\textbf{14.2}}$\pm$13.1 & 11.3$\pm$8.0 & 14.6$\pm$11.2 & \textcolor{red}{\textbf{20.0}}$\pm$20.2 & 17.7$\pm$19.7 & 17.7$\pm$17.1 & \underline{19.0}$\pm$17.5 \\
\bottomrule
\end{tabular}

\vspace{1mm}
\begin{minipage}{\textwidth}
\scriptsize
\raggedleft
Worst in \textcolor{red}{\textbf{red bold}}, second worst \underline{underlined}, across all five
columns; marking otherwise as in Table~\ref{tab:baselines}.
\end{minipage}
\end{table*}

Table~\ref{tab:baselines} reports every method on the same 50 paired worlds per layout; because the worlds are paired we test each comparison with a two-sided Wilcoxon signed-rank test over episodes. Inspect-IL ranks first or second on every metric in both layouts, recovering $0.86$ of the ground-truth cracks in \textit{Inspection} and $0.83$ in \textit{Traversal}.

\textbf{\textit{Inspect-IL inspects better than frontier exploration without mapping better}} \textbf{(Q1)}. The two methods map the room equally well, with zone coverage $0.96$ versus $0.97$ a tie ($p=0.871$), and their floor recall differs only marginally ($0.89$ versus $0.82$, $p=0.057$). The entire recall gap is vertical: frontier recovers the crack on the column face in $0.32$ of episodes against our $0.80$ ($p<0.0001$), and only $0.01$ of the surface it scans lies on the column, against our $0.18$. Its aim error is also roughly twice ours ($0.64$~m versus $0.35$~m, $p<0.0001$), because a defect detected opportunistically from a coverage path is photographed from wherever the path happened to pass. We stress that this is not an efficiency result. Frontier maps the zone at least as completely as we do and is the safest method in the table, with $0.00$ and $0.06$ collisions per episode against our $0.12$ and $1.10$; our shorter episode duration reflects that Inspect-IL terminates once it believes the zone is done, not that it searches faster.

\textbf{\textit{Retaining inspection state improves on policies conditioned on the current observation}} \textbf{(Q2)}. Both ACT and Diffusion Policy reach for defects they have already photographed: they log $1.96$ and $0.56$ duplicate inspections per episode in \textit{Inspection} against our $0.00$ ($p=0.0001$ and $p=0.0002$), and Inspect-IL records no duplicate in either layout. The same absence of persistent state shows up as wasted attention. Non-inspection dwell is $19.8$ for Inspect-IL against $24.6$ for ACT ($p=0.0024$) and $28.7$ for Diffusion Policy ($p<0.0001$); in \textit{Traversal} the gap widens to $19.9$ against $44.9$ and $40.3$ (both $p<0.0001$). ACT additionally collides more than five times as often as we do in \textit{Inspection} ($0.68$ versus $0.12$, $p=0.0003$). Diffusion Policy is the stronger of the two baselines, and the recall advantage we hold over it is significant in \textit{Inspection} ($0.86$ versus $0.68$, $p=0.0004$) but not in \textit{Traversal} ($0.83$ versus $0.74$, $p=0.129$); in the denser layout the benefit of memory therefore shows in duplication and dwell rather than in how many defects are found.

\textbf{\textit{Inspect-IL reproduces the human expert's inspection strategy, but not its completeness}} \textbf{(Q3)}. The teleoperator documents every defect in every world, so our shortfall in recall is real ($p<0.0001$ in \textit{Inspection}, $p=0.0001$ in \textit{Traversal}); what the policy reproduces is how the expert spends an episode. Aim error is within $5$~cm of the human's in \textit{Inspection} ($0.35$~m versus $0.30$~m, $p=0.049$) and indistinguishable in \textit{Traversal} ($p=0.760$), neither ever re-photographs a documented crack, and both direct a comparable share of their scanning at the column ($0.18$ versus $0.24$). The expert remains the more economical operator, finishing in $73.6$~s against our $83.2$~s in \textit{Inspection} ($p=0.001$) and $73.7$~s against $87.7$~s in \textit{Traversal} ($p<0.0001$); since path length is indistinguishable in both layouts ($p=0.378$, $p=0.352$), that margin is time spent stationary rather than ground covered. The limitation is contact: in \textit{Traversal} our collisions rise to $1.10$ per episode, indistinguishable from ACT's $1.14$ ($p=0.782$) and far above frontier's $0.06$ ($p<0.0001$). This is not inherited from the demonstrations: the teleoperator was never penalized for grazing a barrier, yet still made contact in only $0.18$ episodes, far below our $1.10$ ($p<0.0001$).

\subsection{Ablation Study}

Inspect-IL is the worst column of no row of Table~\ref{tab:ablations} in either layout, while each of the four variants is worst on at least one metric. What no variant does is improve on the full model without giving something back elsewhere, and since each ablation removes one token at a time, the table speaks to the value of each input on its own rather than to how they interact.

\textbf{\textit{Progress memory is the module the policy depends on}} \textbf{(Q4)}. Removing it costs nearly $40\%$ of the recall in \textit{Inspection}, $0.86 \rightarrow 0.52$ ($p<0.0001$), with floor recall falling $0.89 \rightarrow 0.55$ ($p<0.0001$) and column recall $0.80 \rightarrow 0.44$ ($p=0.0001$); zone coverage drops $0.96 \rightarrow 0.92$ ($p=0.0094$) and episodes run longer, $83.2 \rightarrow 89.0$~s ($p=0.031$). The same pattern holds in \textit{Traversal}, where recall falls $0.83 \rightarrow 0.68$ ($p=0.016$) and coverage $0.92 \rightarrow 0.89$ ($p=0.039$). Two metrics move in opposite directions: duplicate inspections rise from $0.00$ to $2.45$ per episode ($p<0.0001$ in \textit{Inspection}; $0.00 \rightarrow 0.22$, $p=0.0039$ in \textit{Traversal}) while aim error \textit{improves}, $0.35$~m $\rightarrow 0.28$~m ($p=0.0017$). The variant has not become worse at seeing or at aiming; it aims slightly better at the smaller set of defects it engages with, and loses recall by returning to cracks it has already photographed instead of moving on. That dissociation is the strongest single result in the table.

\textbf{\textit{The defect-target head improves how a defect is photographed, not how many are found}} \textbf{(Q4)}. It is supported mainly in \textit{Traversal}, where removing it inflates aim error from $0.34$~m to $0.46$~m ($p=0.0005$) and non-inspection dwell from $19.9$ to $22.7$ samples ($p=0.026$): without an explicit prediction of where the defect is, the policy holds the camera on a candidate for longer and still frames it less accurately. In \textit{Inspection} the variant loses recall, $0.86 \rightarrow 0.79$, but only marginally ($p=0.039$), and neither the floor ($p=0.141$) nor the column ($p=0.108$) component is individually significant.

\textbf{\textit{The obstacle-ray token shapes how safely the robot moves}} \textbf{(Q4)}. Collisions increase in both layouts, $0.12 \rightarrow 0.24$ per episode in \textit{Inspection} and $1.10 \rightarrow 1.32$ in \textit{Traversal}, but neither change is significant ($p=0.197$ and $p=0.213$). And yaw effort rises from $190$ to $212$ in \textit{Inspection} ($p=0.024$), so without a proximity signal the policy swings the base more as it works its way around obstacles. Performance falls across the board with it: the variant is the worst or second worst column in nine of the fifteen rows in \textit{Inspection}.

\textbf{\textit{Spatial memory tells the policy where the scene is, not what to inspect}} \textbf{(Q4)}. What the map changes is how the robot moves through the scene it has built. In \textit{Inspection} the variant takes longer to reach its first defect, $9.5 \rightarrow 11.8$~s ($p=0.0078$), and collides more often, $0.12 \rightarrow 0.22$ per episode ($p=0.317$). It also turns the base more, $190 \rightarrow 207$, and takes longer to finish, $83.2 \rightarrow 88.4$~s, neither of which reaches significance on its own ($p=0.114$ and $p=0.051$). We therefore read spatial memory as a representation the policy uses to place itself in the scene rather than to decide what to document.

\section{Conclusion}

We presented Inspect-IL, an imitation learning policy for autonomous infrastructure inspection that couples a spatial memory of the scene, a progress memory of what has already been covered, and an auxiliary defect-target head. It documents more defects than planning and imitation learning baselines, with the margin on the column rather than the floor ($0.80$ versus $0.32$ against frontier exploration), and the ablations trace that advantage to progress memory. Inspect-IL matches neither the expert's completeness nor its clearance from obstacles; reducing contact and deployment on the physical robot are the immediate next steps.

\section*{APPENDIX}

\textbf{Current Status.}
The image feature map is flattened into spatial tokens, each carrying a 2D sinusoidal position embedding so the encoder retains where in the frame a feature appeared. The base heading is encoded as a unit vector to avoid the discontinuity where the angle wraps.

\textbf{Spatial Memory.}
The point sample is recentered in the horizontal plane, shifted so its lowest point sits at zero height, and color-normalized with the statistics of the encoder's pretraining data; each point enters the encoder with its XYZ coordinates and a four-dimensional feature, its color together with its height above that floor. The regional features and their 3D coordinates are each projected via linear layers and summed to form key-value pairs. A fixed set of $R$ learnable query tokens cross-attend to these key-value pairs, producing $R$ compressed spatial tokens:
\begin{equation}
\begin{aligned}
\text{KV}_i &= W_f h_i + W_p p_i, \quad \hat{Q} = \text{CrossAttn}(Q, \text{KV}, \text{KV}), \\
\tilde{Q} &= \text{LN}(Q + \hat{Q}), \quad {r}_t = \text{LN}(\tilde{Q} + \text{FFN}(\tilde{Q}))
\end{aligned}
\end{equation}
where $W_f \in \mathbb{R}^{d \times d_r}$ and $W_p \in \mathbb{R}^{d \times 3}$ are learned projection matrices, and $Q \in \mathbb{R}^{R \times d}$ are the learnable query tokens. These are concatenated with the global feature, projected via a linear layer, and appended to the transformer encoder input:
\begin{equation}
\mathcal{M}^{\text{sp}}_t = \left[r_t; W_g g_t \right],
\end{equation}
where $W_g \in \mathbb{R}^{d \times d_g}$ projects the global feature to the transformer embedding dimension. Each of the $R$ tokens also carries a learned embedding tied to its slot, which lets a query settle into a consistent role rather than being interchangeable with the rest.

\textbf{Progress Memory.}
Each row of the inspection summary holds eight quantities: (1) its 3D position; (2) the number of points assigned to it; (3) its distance and (4) the map-frame 2D unit direction from the current gaze toward it; (5) the mean and (6) the standard deviation of the 2D unit viewing directions of its points; (7) a recency value; and (8) a type channel marking the row as current gaze, scanned, or inspected. The point count is a true cluster size only for the scanned rows; the gaze and inspected rows carry a constant one, which also flags a slot as occupied. Recency separates the row kinds in time: a scanned cluster's decays as the episode goes on, while an inspected defect is pinned at the maximum. Each row of $S_t$ and $F_t$ is passed through a shared two-layer MLP, giving one token per row:
\begin{equation}
    \mathcal{M}^{\text{pr}}_t = \left[ \{\phi_S(S_t^{(i)})\}_{i=1}^{20} ; \ \{\phi_F(F_t^{(j)})\}_{j=1}^{5} \right],
\end{equation}
where $\phi_S$ and $\phi_F$ are two-layer MLPs with ReLU activation, for $25$ tokens in total, each carrying its own learned positional embedding. We normalize both summaries per column against dataset statistics and re-zero the padding rows afterwards, so that an empty slot stays a clean zero rather than becoming whatever a missing row's mean happens to encode.

\textbf{Inspection-Target Labels.}
A look through a mapped wall scores zero: we cast a ray across the occupancy grid from the base to just short of the target, so that its own surface does not occlude it, and treat unknown cells as free so that unmapped space never suppresses a genuine sighting.

\bibliographystyle{IEEEtran}
\bibliography{reference}

\end{document}